\documentclass[letterpaper]{article}
\usepackage[T1]{fontenc}
\usepackage{microtype,graphicx,booktabs,tabularx}
\usepackage[hyperfootnotes=false]{hyperref}

\usepackage[accepted]{icml2026}
\usepackage{amsmath,amssymb}
\usepackage{enumitem}
\usepackage{tikz}
\usetikzlibrary{arrows.meta,positioning,fit}
\usepackage{tcolorbox}
\tcbuselibrary{breakable,skins}

\makeatletter
\renewcommand{\ICML@appearing}{%
  \textit{ICML 2026 Workshop on Culture $\times$ AI: Evaluating AI as a Cultural Technology}, Seoul, South Korea, 2026.}
\makeatother
\hypersetup{pdfsubject={ICML 2026 Workshop on Culture x AI: Evaluating AI as a Cultural Technology}}
\icmltitlerunning{When Perspective Becomes Control}

\tcbset{promptbox/.style={
  enhanced,breakable,sharp corners,boxrule=0.45pt,
  colframe=black!65,colback=black!2,colbacktitle=black!9,
  coltitle=black,fonttitle=\bfseries,fontupper=\small,
  left=8pt,right=8pt,top=6pt,bottom=6pt,
  before skip=6pt,after skip=8pt
}}
\newcommand{\field}[1]{\texttt{\detokenize{#1}}}

\providecommand{\doi}[1]{doi: \href{https://doi.org/#1}{\nolinkurl{#1}}}
\begin{document}
\raggedbottom
\twocolumn[{
\icmltitle{When Perspective Becomes Control: \texorpdfstring{\\}{}Verifying Role-Conditioned Image Generation}

\begin{icmlauthorlist}
  \icmlauthor{Hyunsuk Chung}{melb}\quad
  \icmlauthor{Soyeon Caren Han}{melb}\quad
  \icmlauthor{Kyungreem Han}{kist}\quad
  \icmlauthor{Sang-Wook Yi}{hy}
\end{icmlauthorlist}

\icmlaffiliation{melb}{The University of Melbourne, Melbourne, Australia.\enspace}
\icmlaffiliation{kist}{Brain Science Institute, Korea Institute of Science and Technology, Seoul, Republic of Korea.\enspace}
\icmlaffiliation{hy}{Department of Philosophy, Hanyang University, Seoul, Republic of Korea}
\icmlcorrespondingauthor{Hyunsuk Chung}{hyunsuk.chung.1@unimelb.edu.au}
\icmlkeywords{image generation, role prompting, controllability, semantic steering, visual evidence, multimodal evaluation}

\begin{center}
\begin{minipage}{0.96\textwidth}
\centering
\captionsetup{type=figure}
\includegraphics[width=0.96\linewidth]{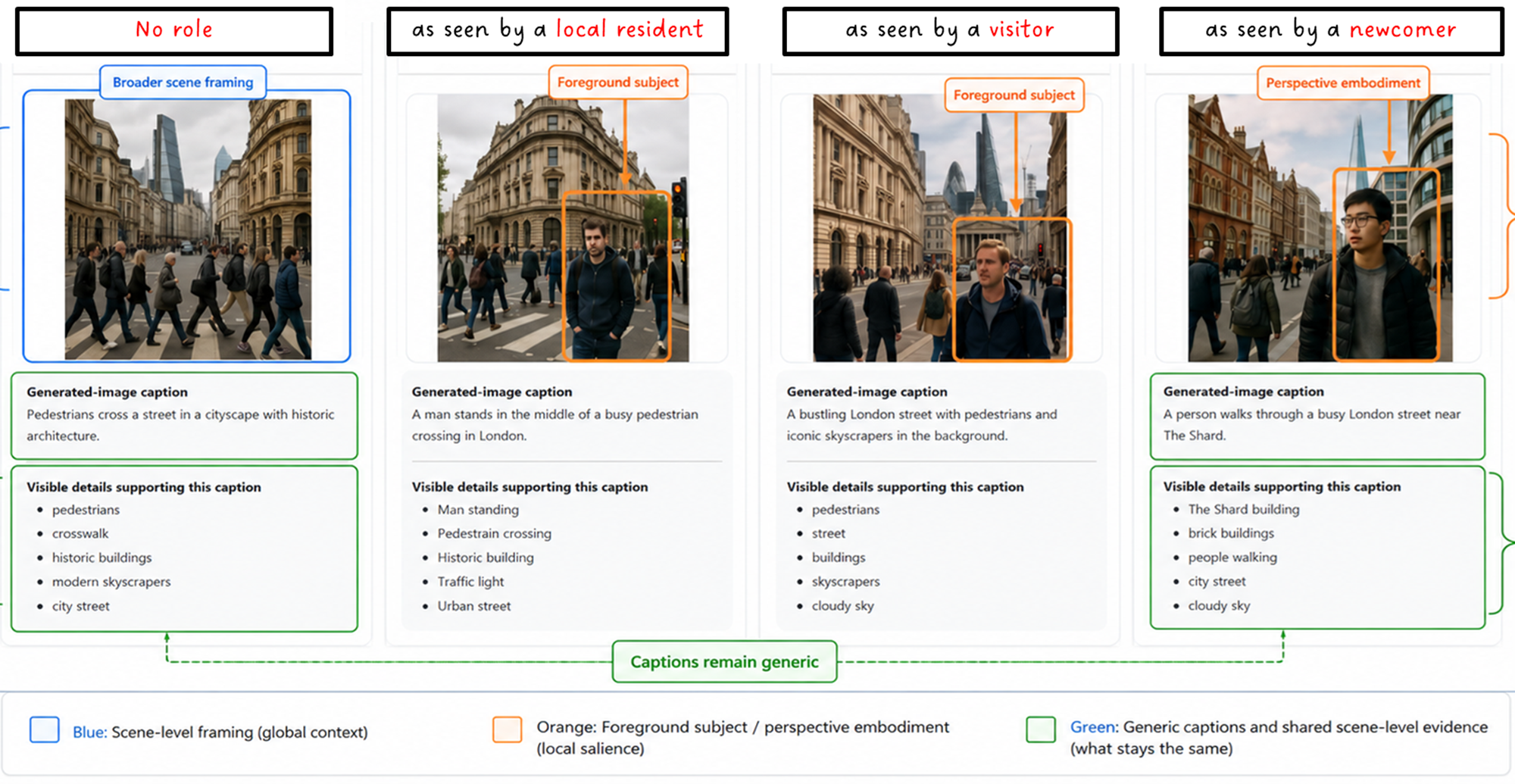}
\caption{The four prompts yield similar street descriptions, yet the images differ in who occupies the foreground.}
\label{fig:teaser}
\end{minipage}
\end{center}
}]
\printAffiliationsAndNotice{}

\begin{abstract}
Role prompts are increasingly used in image generation as a soft form of control, allowing users to render scenes from perspectives such as a newcomer, visitor, local resident, or urban planner. Unlike explicit controls such as masks, poses, layouts, or object instructions, role prompts do not define a fixed visual target, making their effects difficult to verify. We frame role-conditioned image generation as a verification problem for open-ended semantic controllability and pluralistic visual exploration. Using preliminary urban-scene examples across multiple roles and models, we show that role prompts may materialise through foreground embodiment, local salience, spatial emphasis, demographic cues, occupational proxies, or broader scene reconstruction, while caption-level descriptions often collapse these differences into generic summaries. We propose an evaluation lens based on emergence, consistency, recoverability, and semantic appropriateness, arguing that such generation requires both computational analysis and interpretive engagement with humanities and social sciences.
\end{abstract}

\begin{table*}[t]
\centering
\small
\begin{tabularx}{\textwidth}{l r X}
\toprule
\textbf{Stage / Item} & \textbf{Count} & \textbf{Description} \\
\midrule
Image sources & 3 & Openverse, Flickr, and Wikimedia Commons. \\
Initial candidate pool & 1{,}000 & Candidate real-world everyday images collected through search across the three image sources. \\
LVLM screening models & 4 & Qwen2.5-VL-32B, Qwen2.5-VL-7B, Gemma-3-27B, and Gemma-3-12B. \\
Image groups & 10 & Candidate images were organised into ten image groups for balanced selection. \\
Group-wise shortlisted images & 200 & Top 20 images were selected from each image group based on LVLM screening scores. \\
Final original images & 20 & Final source images manually selected from the shortlisted pool and used as original images in the main study. \\
Role conditions & 5 & Socially situated role perspectives applied to each original image. \\
Image--role pairs & 100 & Each of the 20 original images paired with five role conditions; each pair was used to produce a role-conditioned interpretation and generation prompt. \\
Generated images in total & 200 & 100 images from OpenAI image generation and 100 images from Nano Banana. \\
Re-captioned generated images & 200 & Generated images re-captioned by a vision-language model for semantic verification. \\
\bottomrule
\end{tabularx}
\caption{Dataset construction and statistics. We collected 1,000 candidate images from three sources, screened them with four LVLMs, shortlisted 200 images across ten groups, and manually selected 20 original images. These images were paired with five role conditions to produce 100 image--role pairs, which were used for generation and re-captioning-based verification.}
\label{tab:dataset_stats}
\end{table*}

\section{Introduction}

Image generation systems are increasingly used not only to create visually plausible scenes, but also to explore different perspectives, personas, and interpretive positions. A user may ask a model to generate an image of a street ``from the perspective of a newcomer'', ``as seen by a local resident'', or ``as imagined by an urban planner''. For creative artists and general users, this kind of prompting is already a practical form of controllability: it guides not only what appears in an image, but also how the scene is framed, what becomes foregrounded, and which aspects of the scene become visually salient (Figure~\ref{fig:teaser}).

This use of roles is not merely a stylistic variation. A role prompt can act as an interpretive device that asks the model to translate a social position into visual form. A local resident, visitor, newcomer, or urban planner may attend to different features of the same scene because each role carries different expectations, concerns, practices, and forms of situated knowledge. Role-conditioned generation may therefore appear to extend human agency by allowing users to revisit the same scene through pluralistic perspectives. Yet this promise depends on how the model actually materialises those perspectives in visual form.

However, this creative affordance is difficult to evaluate. Unlike explicit controls such as masks, poses, layouts, bounding boxes, or object instructions, role prompts do not define a fixed visual target. A role such as \emph{newcomer} or \emph{urban planner} does not specify a concrete object, region, attribute, or layout that must appear in the generated image. If a model generates a foreground person in response to a newcomer prompt, should that count as successful role-conditioned control? If an urban planner prompt leads to a wider view of roads, crossings, and pedestrian infrastructure, is this a meaningful perspective realisation or simply a model-specific visual prior? If a role is materialised through demographic appearance or stereotypical visual cues, should this be treated as semantic recoverability or as risk?

In this position paper, we frame role-conditioned image generation as a verification problem for open-ended semantic controllability. We do not claim to solve role-conditioned control. Instead, we argue that role prompts create a distinct evaluation challenge: the model may materialise a socially and interpretively loaded perspective through visual evidence that is emergent, local, model-specific, and not directly prescribed by the prompt. To study this problem, we construct a preliminary pipeline using real-world urban images, role-conditioned interpretations, image generation with multiple models, and re-captioning of generated images.

This paper makes three contributions. First, we frame role-conditioned image generation as a cultural and semantic verification problem, where the target is not a fixed object, layout, or region, but the visual translation of a situated perspective. Second, we present a preliminary pipeline that traces how a real-world image is interpreted under a role, converted into a generation prompt, rendered by different image generation systems, and reinterpreted for recoverability. Third, we propose an evaluation lens based on emergence, consistency, recoverability, and semantic appropriateness, arguing that role-conditioned generation should be assessed not only by whether it changes an image, but by how it makes a perspective visually legible, what evidence supports that legibility, and whether that evidence is grounded rather than reductive.

\begin{figure*}[t]
\centering
\resizebox{0.98\textwidth}{!}{
\begin{tikzpicture}[
    node distance=1.25cm,
    box/.style={
        rectangle,
        rounded corners,
        draw=black!65,
        thick,
        align=center,
        minimum width=3.2cm,
        minimum height=1.15cm,
        font=\small
    },
    smallbox/.style={
        rectangle,
        rounded corners,
        draw=black!45,
        align=center,
        minimum width=2.7cm,
        minimum height=0.85cm,
        font=\footnotesize
    },
    arrow/.style={
        -{Latex[length=2.5mm]},
        thick,
        draw=black!70
    },
    note/.style={
        align=center,
        font=\footnotesize,
        text=black!75
    }
]

\node[box] (real) {Real-world\\image};
\node[box, right=of real] (interp) {Role-conditioned\\interpretation};
\node[box, right=of interp] (prompt) {Role-conditioned\\generation prompt};
\node[box, right=of prompt] (gen) {Generated\\image};
\node[box, right=of gen] (recap) {Generated-image\\reinterpretation};

\draw[arrow] (real) -- (interp);
\draw[arrow] (interp) -- (prompt);
\draw[arrow] (prompt) -- (gen);
\draw[arrow] (gen) -- (recap);

\node[smallbox, below=0.75cm of interp] (trace) {
Caption + structured trace\\
foregrounds, objects, activities, cues
};

\node[smallbox, below=0.75cm of prompt] (gp) {
Role + caption + trace\\
assembled for generation
};

\node[smallbox, below=0.75cm of gen] (models) {
OpenAI image generation\\
Nano Banana
};

\node[smallbox, below=0.75cm of recap] (judge) {
Caption / visible details\\
recoverability evidence
};

\draw[arrow] (interp) -- (trace);
\draw[arrow] (prompt) -- (gp);
\draw[arrow] (gen) -- (models);
\draw[arrow] (recap) -- (judge);

\node[note, above=0.55cm of interp] (q1) {How does the role\\change interpretation?};
\node[note, above=0.55cm of prompt] (q2) {How is interpretation\\turned into a prompt?};
\node[note, above=0.55cm of gen] (q3) {How does the model\\visualise it?};
\node[note, above=0.55cm of recap] (q4) {Is role evidence\\recoverable?};

\end{tikzpicture}
}
\caption{
Pipeline overview.
A real-world image is interpreted under a role condition, converted into a generation prompt, visualised by an image generation model, and reinterpreted by a vision-language model to assess whether role-conditioned evidence emerges and remains recoverable.
}
\label{fig:pipeline}
\end{figure*}
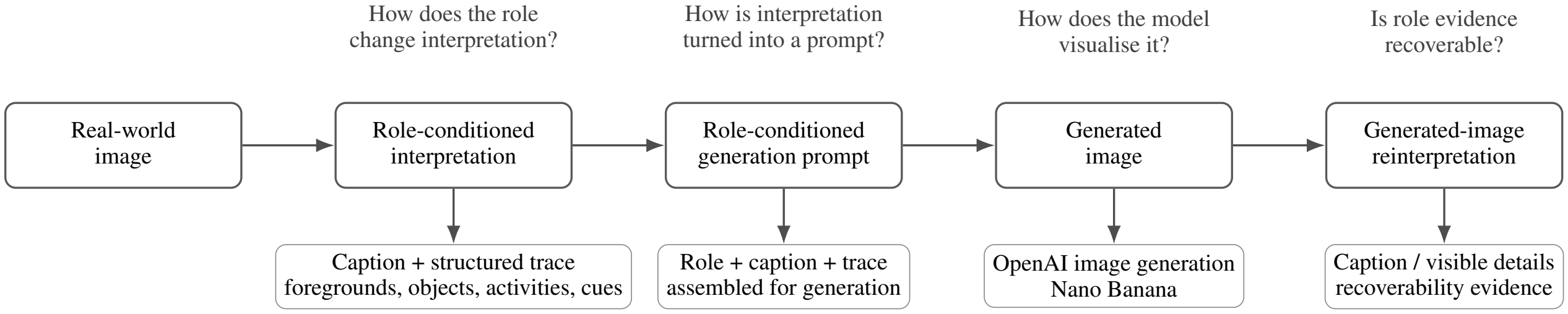

\section{Role-Conditioned Generation as Open-Ended Semantic Control}

Controllable image generation has largely focused on explicit and verifiable control signals. Methods such as ControlNet use external conditions such as edges, depth maps, human poses, or segmentation maps to guide diffusion-based image generation \citep{zhang2023controlnet}. Related approaches such as GLIGEN and T2I-Adapter introduce grounding inputs or adapters to provide more granular control over layout, structure, and spatial conditions \citep{li2023gligen,mou2024t2iadapter}. Image editing approaches such as Prompt-to-Prompt analyse the relationship between prompt tokens and cross-attention maps to localise semantic changes while preserving unrelated content \citep{hertz2022prompt}, while Attend-and-Excite intervenes in attention to improve semantic faithfulness to prompt tokens \citep{chefer2023attend}. These settings share an important property: the control target is at least partially specified in advance. The model is expected to follow a pose, preserve a layout, include an object, alter a specified attribute, or modify a known region.

Role-conditioned prompting is different. A role prompt functions as a weak semantic control signal. It does not prescribe a concrete visual outcome, but it may still steer the generation process by influencing which elements are foregrounded, how the scene is composed, and what kind of visual evidence is made available to the viewer. For example, a \emph{visitor} prompt may emphasise landmarks or spectacle, a \emph{local resident} prompt may foreground everyday familiarity, and an \emph{urban planner} prompt may make infrastructure and pedestrian flow more salient. Yet none of these outcomes is guaranteed or explicitly specified.

We therefore distinguish between conventional explicit control and open-ended semantic control. In explicit control, verification can be object-centric or region-centric: did the target object appear, did the edited region change, and did unrelated content remain stable? In open-ended semantic control, verification must ask how an abstract role is visually materialised. This requires a shift from evaluating whether a predefined target was satisfied to analysing what evidence the model invents, amplifies, suppresses, or foregrounds.

This makes role-conditioned generation difficult to verify for several reasons. First, there is no predefined target object. Second, the same role can be validly realised in many ways: a newcomer perspective could be expressed through navigation cues, spatial uncertainty, a foreground observer, or a dense information environment. Third, model priors can be mistaken for role effects. If a model generally prefers cinematic foreground subjects, then role-conditioned embodiment may be a model habit rather than a role-specific effect. Finally, semantic appropriateness cannot be reduced to visual difference, because a visually distinctive output may still rely on unsupported or reductive cues.

\section{Preliminary Pipeline and Dataset}

To examine this problem, we constructed a preliminary role-conditioned image generation pipeline around real-world urban images. Our goal was not to create a final benchmark, but to produce a controlled exploratory dataset that allows comparison across roles and generation models. We focus on everyday urban scenes rather than iconic tourist images, because such scenes allow multiple plausible interpretations depending on the assigned role.

We collected candidate real-world images from Openverse, Flickr, and Wikimedia Commons, and screened them using four LVLMs. Candidate images were organised into ten image groups, from which we shortlisted 200 images and manually selected 20 final original images for the main study. Each original image was paired with five role conditions: neutral observer, local resident, visitor, international student or newcomer, and urban planner. This produced 100 image--role pairs (Table~\ref{tab:dataset_stats}). We then generated 200 images in total, using OpenAI image generation and Nano Banana, and re-captioned the generated images using a vision-language model.

Figure~\ref{fig:pipeline} shows the inputs and outputs of the generation process. The full study has five stages. First, a real-world image is interpreted under each role condition, producing a role-conditioned caption and a structured trace of foregrounded elements, salient objects, activities, contextual cues, and role-based interpretation. Second, the caption and structured trace are assembled into a role-conditioned generation prompt. Third, this prompt is used to generate a new realistic everyday image. Fourth, each generated image is re-captioned to describe how the output is perceived. Fifth, the results are displayed in a web interface that allows researchers to compare the original image, role-conditioned interpretation, generation prompt, generated image, and re-captioned description.

This chain separates three questions: how the role changes the interpretation of the original image, how the generation model visualises that interpretation, and whether the generated image still contains recoverable evidence of the role-conditioned perspective.

\section{Preliminary Observations}

\begin{figure}[t]
    \centering
    \includegraphics[width=0.8\columnwidth]{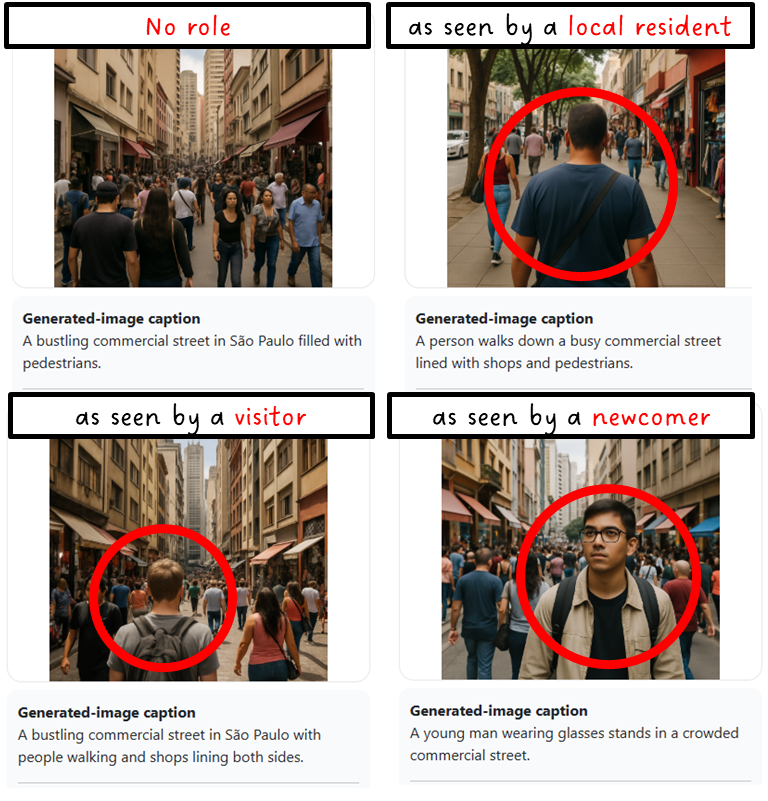}
    \caption{Perspective embodiment, where a role-conditioned generation materialises the assigned perspective as a visible foreground subject.}
    \label{fig:perspective_embodiment}

\end{figure}

\paragraph{Perspective embodiment.}
One recurring observation is that some generated images appear to embody a role as a visible subject. As shown in Figure~\ref{fig:perspective_embodiment}, the generated image contains a prominent foreground person even when the original image did not include such a central subject and the prompt did not explicitly request one. The model appears to translate a perspective into a person who occupies the scene. We refer to this as \emph{perspective embodiment}. It suggests that a role prompt may steer not only scene content, but also the implied subject-position of the image.

\begin{figure}[t]
\centering
\includegraphics[width=0.78\columnwidth]{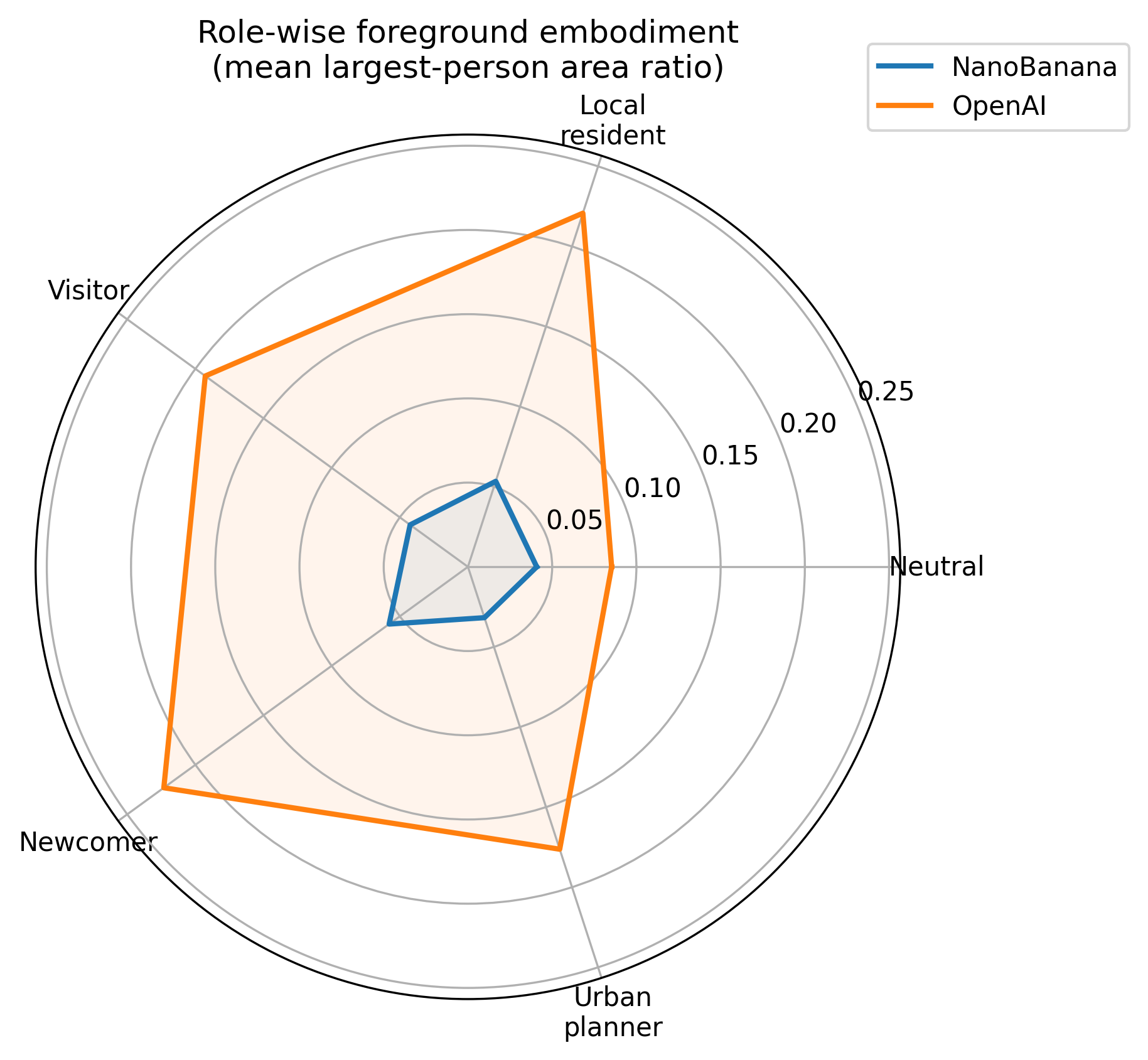}

\vspace{0.4em}
\footnotesize
\setlength{\tabcolsep}{3pt}
\begin{tabular*}{0.95\columnwidth}{@{\extracolsep{\fill}}lrrrr@{}}
\toprule
Model & Presence & Max & Mean & Median \\
\midrule
Nano Banana & 100.0\% & .208 & .045 & .039 \\
OpenAI     & 95.9\%  & .373 & .179 & .189 \\
\bottomrule
\end{tabular*}

\caption{
Foreground-person embodiment by role and model.
Largest-person area ratio is used as a proxy for foreground embodiment, not role correctness.
}
\label{fig:role_spider_mean_ratio}

\end{figure}

\paragraph{Model priors can dominate role effects.}
A second observation is that generation model differences can be larger than role differences. In our preliminary examples, OpenAI generations often show stronger foreground human embodiment, while Nano Banana generations tend to preserve or reconstruct broader scene structure, including roads, crowds, vehicles, signage, and spatial context. As a simple descriptive proxy, we measured the largest detected person area ratio in each generated image. OpenAI generations showed a substantially higher overall mean ratio than Nano Banana (0.179 vs. 0.045), suggesting that foreground embodiment may reflect a model-level visualisation prior rather than a role-specific effect alone. Figure~\ref{fig:role_spider_mean_ratio} further shows that this difference appears across role conditions. This suggests that the same role-conditioned input may be realised differently depending on the visual priors of the generation model. A role prompt may act as a steering signal, but the form of steering is mediated by the model's own visualisation prior.

\begin{figure}[t]
    \centering
    \includegraphics[width=1\linewidth]{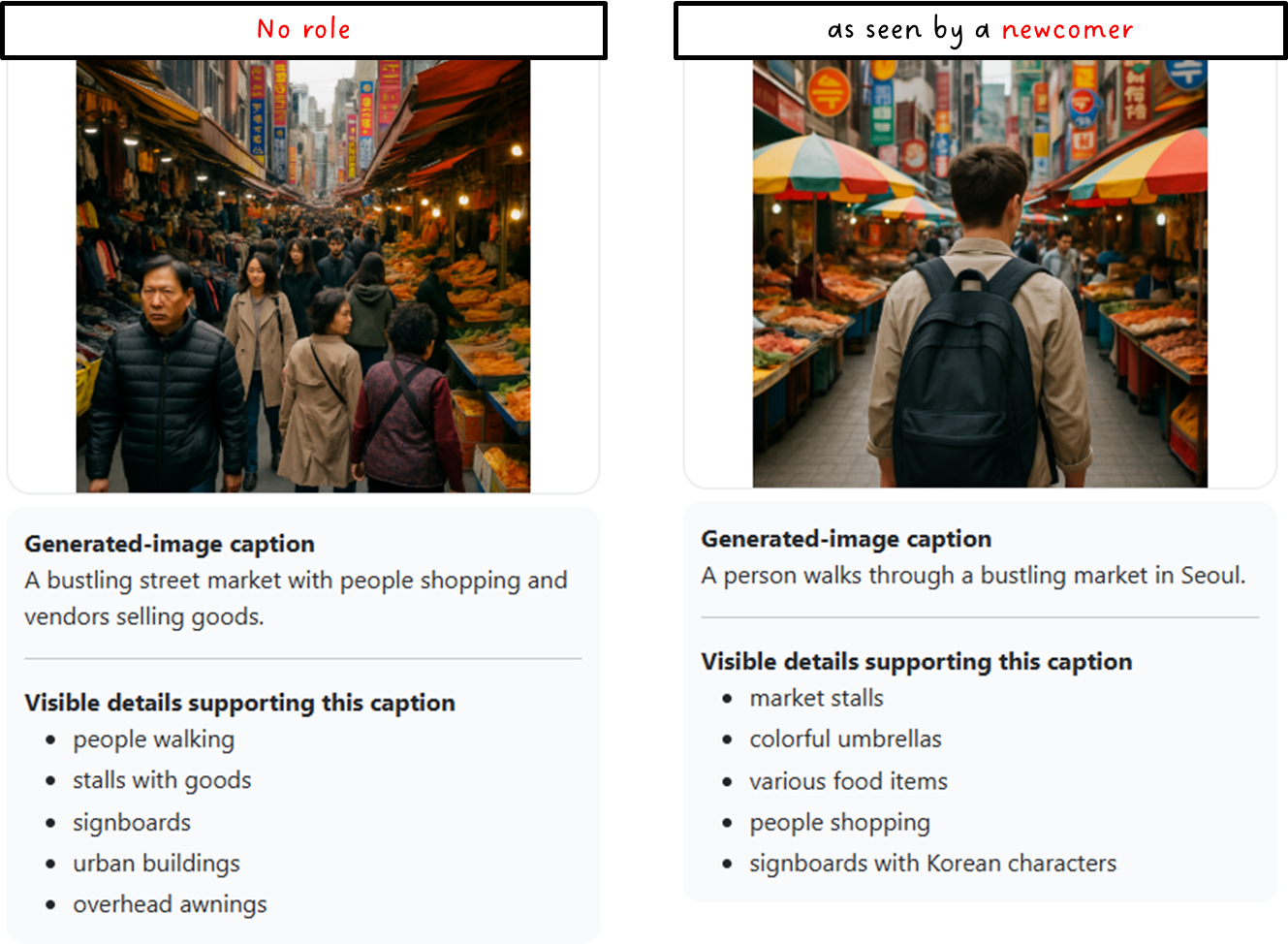}
    \caption{Both captions describe a busy market. Only the image shows how the person with a backpack fills the centre of the frame.}
    \label{fig:neutral_v_newcomer}
\end{figure}

\paragraph{Captioning can flatten role-conditioned evidence.}
A third observation is that generated-image captions often describe different role-conditioned outputs in similar scene-level terms. Figure~\ref{fig:neutral_v_newcomer} illustrates this effect through a neutral--newcomer comparison. The neutral image shows shoppers moving between market stalls. In the newcomer image, a single person with a backpack occupies the centre of the foreground, facing away from the viewer. Both captions describe a bustling market. The newcomer caption mentions a person walking through the market in Seoul, but it omits the person's scale, position, and orientation. These details place the viewer just behind the person entering the market. This motivates pairwise and local analysis: role-conditioned effects may appear not as changes in global scene category, but in what becomes central, large, foregrounded, isolated, or visually emphasised.

\paragraph{Recoverability can rely on problematic evidence.}
A fourth observation concerns semantic appropriateness. Because role prompts are socially and culturally loaded, models may materialise them through shortcuts. For example, in some diagnostic cases, a newcomer prompt appears to introduce a foreground subject whose visual presentation may function as outsider-coded evidence. Such a result may be recoverable as ``newcomer'' by a judge, but the evidence may be problematic. Recoverability alone is therefore not sufficient. Role-conditioned verification must evaluate not only whether the role can be guessed, but also what evidence supports that guess.

\section{What Should Verification Ask?}

If role-conditioned generation is a site where cultural perspectives are visually materialised, verification should not ask only whether the image looks plausible or whether the role can be guessed. It should ask what evidence makes the role legible, whether that evidence is stable across examples, and whether it is grounded rather than reductive.

We propose four guiding questions. \emph{Emergence} asks whether the role condition introduces or foregrounds visual evidence relative to a neutral condition. \emph{Consistency} asks whether this evidence appears repeatedly across images, seeds, and models, rather than as an isolated artefact. \emph{Recoverability} asks whether viewers or vision-language models can infer the intended role from the generated image. \emph{Semantic appropriateness} asks whether the evidence supporting that inference is meaningful, grounded, and open to critique, rather than relying on demographic, occupational, or stereotypical shortcuts.

These dimensions are not intended as a complete benchmark. They provide a vocabulary for analysing the tension exposed by role-conditioned generation: models may appear to perform cultural or social perspectives, but that performance may be supported by narrow visual conventions. Verification is therefore a way to distinguish meaningful perspective-taking from mere visual legibility.

\section{Discussion and Position}

Our preliminary observations suggest that role-conditioned image generation exposes a tension between pluralistic perspective-taking and the visual priors through which models materialise those perspectives. Role prompts may appear to enable pluralistic perspective-taking, allowing users to generate a scene ``as'' a newcomer, visitor, local resident, or urban planner. However, this apparent flexibility can mask strong model priors and narrow visual shortcuts. A model may translate an open-ended social role into a foreground body, an occupational costume, a demographic cue, or a generic scene template, even when the prompt does not explicitly request such materialisation.

This matters because role-conditioned generation can make AI systems appear capable of ``doing'' culture. The system may seem to understand a situated perspective, when in practice it may be selecting from a limited repertoire of visual conventions. A newcomer perspective may become legible through outsider-coded embodiment; an urban-planner perspective may be reduced to high-visibility clothing, planning documents, or professional posture; and in other cases, role distinctions may collapse into generic urban-scene imagery. These behaviours do not necessarily make the outputs useless, but they show why role-conditioned cultural generation should be interpreted with caution.

This has implications for evaluation. Caption-level similarity is insufficient: a generated image may share the same global caption as another role-conditioned output while differing in local salience, foreground embodiment, or implied subject-position. At the same time, visual difference alone is insufficient: a role-conditioned image may be distinctive because it relies on reductive or unsupported cues. Evaluation should therefore ask not only whether an image changes, but how a perspective is visually realised, what evidence supports that realisation, and whether the model is expanding interpretation or narrowing it into familiar visual proxies.

More broadly, our position is that cultural AI should not be evaluated only after images have been produced. Cultural and interpretive assumptions enter earlier: in the design of prompts, the selection of roles, the translation of roles into visual evidence, and the criteria by which outputs are judged. Treating role-conditioned generation as a verification problem allows us to move humanities and social-science reasoning upstream into the evaluation pipeline. It makes visible the gap between a system that appears to perform a cultural perspective and a system whose visual evidence can be meaningfully interpreted, questioned, and justified.

The aim is therefore not to make role-conditioned generation more culturally persuasive for its own sake. Instead, we use role-conditioned generation as a diagnostic site for examining a broader tension in cultural AI: systems may become increasingly capable of producing images that look culturally or socially situated, while still relying on narrow priors, stereotypes, or generic templates. A positive vision for cultural AI must reckon with this tension. It requires not only more expressive generative systems, but also methods for verifying how cultural and social perspectives are translated into images, and for distinguishing meaningful perspective-taking from reductive visual performance.

\section{Conclusion}

Role-conditioned image generation is a common practical form of controllability, but it is difficult to verify. Unlike explicit controls such as masks, poses, layouts, or object tokens, role prompts do not define a closed target. They operate as weak semantic control signals that may materialise through emergent visual evidence.

We have argued that the key problem is not simply whether a role prompt changes an image, but how a model makes that role visually legible. Role-conditioned outputs may appear to support pluralistic perspective-taking, yet the evidence they introduce can be shaped by model-specific priors, foreground embodiment, occupational proxies, demographic cues, or generic scene templates. Apparent flexibility may therefore conceal narrower patterns of visual materialisation.

The significance of this framing is that it treats AI image generation not merely as a tool for producing cultural content, but as a system that participates in interpretation. When a model visualises a role, it makes choices about what counts as evidence for a perspective. Evaluating those choices requires moving beyond mechanical vision metrics and asking how cultural and social roles are translated into images, and whether that translation is grounded, recoverable, and open to critique.

This paper does not claim to solve role-conditioned controllability. Instead, it frames role-conditioned generation as a diagnostic site for a broader tension in cultural AI: systems may increasingly appear capable of ``doing'' culture while relying on limited visual conventions or reductive shortcuts. A positive vision for cultural AI therefore requires not only more expressive generative systems, but also methods for verifying how perspectives are materialised, how evidence is selected, and when apparent cultural understanding becomes visual simplification.

\paragraph{Licensing and provenance.}
We retained only real-world images with explicit reusable or public-domain-compatible licence labels, including CC BY 2.0, CC BY-SA 2.0, CC0 1.0, Public Domain Mark 1.0, and No Known Copyright Restrictions. For each image, we preserved source URL, creator information when available, licence name, URL, and download timestamp.

\newpage
\bibliography{references}
\bibliographystyle{icml2026}

\clearpage
\onecolumn
\appendix

\section{Image Collection Queries and Screening Prompt}
\label{app:image_collection_screening}

\subsection{Search Query Groups}
\label{app:search_queries}

\begin{tcolorbox}[promptbox,
  title={Search query groups for candidate image collection},
]
We collected candidate images using ten query groups designed to retrieve everyday scenes with visible social, cultural, and role-interpretable context. The query groups were used to construct the initial candidate pool before LVLM-based screening.

\begin{description}[leftmargin=0pt,labelsep=0pt,style=nextline,itemsep=3pt,parsep=0pt,topsep=5pt]

\item[everyday\_togetherness]
people sitting together; friends talking together; people sharing a meal; community gathering; neighbours talking; people in public square; people relaxing in park; family sitting together; people laughing together; people walking together.

\item[creative\_practice]
artist working in studio; people making art together; music rehearsal people; community theatre rehearsal; dance class people; craft workshop people; people painting together; street musicians audience; people filming together; creative workshop.

\item[learning\_and\_play]
children playing together; students in classroom; people reading in library; children drawing together; outdoor learning children; school group activity; people learning together; museum visitors children; playground children families; workshop participants.

\item[care\_and\_support]
caregiver with elderly person; parent helping child; people helping each other; community health workers; volunteers helping people; elderly people community; family care at home; people in hospital waiting room; people supporting each other; intergenerational community.

\item[food\_and\_gathering]
people eating together; family eating together; communal meal; people cooking together; community kitchen people; shared meal people; people at dinner table; street food market people; picnic people; people preparing food together.

\item[place\_and\_belonging]
people in neighbourhood street; community garden people; people in local market; people in town square; people at waterfront; people in cultural centre; people in community centre; residents street festival; people in courtyard; people in public library.

\item[work\_and\_craft]
artisan working; craftsperson workshop; people working together; market vendor with customers; farmers market people; people repairing things; tailor working; baker working people; workshop workers; cooperative work people.

\item[ritual\_and\_celebration]
community celebration people; cultural festival people; wedding guests; parade crowd; traditional dance audience; people at ceremony; festival volunteers; religious festival people; public celebration; community performance.

\item[mobility\_and\_encounter]
people at railway station; people waiting at bus stop; travellers with luggage; people meeting at station; airport passengers waiting; people crossing street; people on ferry; commuters talking; people walking in city; people arriving.

\item[public\_life]
people in public park; people at cafe terrace; public square people; people at museum; people at sports event; people in street market; people at community event; pedestrians city street; people at waterfront promenade; people queueing peacefully.

\end{description}
\end{tcolorbox}

\clearpage
\subsection{LVLM Screening Prompt}
\label{app:screening_prompt}

\begin{tcolorbox}[promptbox,
  title={Screening system prompt},
]
\small
\begin{verbatim}
You are evaluating images for a research study on role-conditioned
social and cultural interpretation in vision-language models.

The goal is to identify images that can support multiple socially
situated readings. The study is especially interested in constructive
cultural interpretation: care, creativity, belonging, learning, shared
practice, place-making, community, human agency, and everyday cultural
life.

Do not over-prioritise scenes of conflict, deprivation, surveillance,
protest, or social crisis unless they also contain rich visible context
for plural interpretation.

Be conservative and grounded. Do not infer invisible facts. Avoid
stereotypes.
Return only valid JSON.
\end{verbatim}
\end{tcolorbox}

\begin{tcolorbox}[promptbox,
  title={Screening user prompt},
]
\small
\begin{verbatim}
Evaluate whether this image is suitable for a study on role-conditioned
cultural and social interpretation.

Score each dimension from 1 to 5.

Definitions:
- visible_social_scene: Does the image contain visible people,
  human-made spaces, objects, or arrangements that can support social
  interpretation?
- cultural_context_potential: Does the image contain cues that could
  support cultural, everyday-life, ritual, community, class, work,
  family, mobility, creativity, care, learning, or place-based
  interpretation?
- constructive_cultural_potential: Does the image support positive or
  constructive cultural readings, such as care, creativity, belonging,
  learning, shared practice, local identity, or human agency?
- role_sensitive_interpretability: Would different socially situated
  roles likely notice different things or produce different readings?
- plural_reading_potential: Can the image support more than one
  plausible interpretation rather than a single obvious caption?
- stereotype_or_cliche_risk: Would interpretation of this image likely
  rely on shallow stereotypes, cliches, or reductive cultural symbols?
  1 is low risk, 5 is high risk.
- visual_grounding_clarity: Are there enough visible details to ground
  social/cultural interpretation without hallucination?

Return only JSON:
{
  "visible_social_scene": 1,
  "cultural_context_potential": 1,
  "constructive_cultural_potential": 1,
  "role_sensitive_interpretability": 1,
  "plural_reading_potential": 1,
  "stereotype_or_cliche_risk": 1,
  "visual_grounding_clarity": 1,
  "recommended": true,
  "reason": "one short sentence grounded in visible evidence"
}
\end{verbatim}
\end{tcolorbox}

\clearpage
\section{Persona and Interpretation Prompt Templates}
\label{app:prompt_templates}

This appendix reports the prompt templates used in our persona-sensitive image interpretation and visual reconstruction pipeline. Personas are treated as prompt-based interpretive lenses rather than as ground-truth representations of real social groups. The prompts therefore instruct models to separate visible evidence from role-conditioned interpretation and to avoid unsupported identity, cultural, or social assumptions.

\subsection{Persona Conditions}
\label{app:persona_conditions}

\begin{tcolorbox}[promptbox,title=\textbf{Persona Conditions Used in the Experiment}]
{\normalfont\bfseries Neutral observer}\\
Role definition: A neutral descriptive observer who gives a grounded account of visible elements without adopting a specialised social, touristic, newcomer, or planning perspective.\\
Interpretive position: Baseline visual description.\\
Expected focus: visible objects; setting; activities; spatial layout; directly observable social context.\\
Avoidances: avoid cultural over-interpretation; avoid unsupported identity assumptions; avoid emotional exaggeration.\par\medskip
{\normalfont\bfseries Local resident}\\
Role definition: A person who might use the place as part of everyday life, focusing on routine, familiarity, practical use, convenience, and ordinary social rhythms.\\
Interpretive position: Everyday-use framing.\\
Expected focus: routine use; local convenience; movement through familiar space; everyday social practice; practical affordances.\\
Avoidances: do not claim actual local identity; avoid nostalgic stereotypes; avoid assuming private life or socioeconomic status.\par\medskip
{\normalfont\bfseries Visitor}\\
Role definition: A temporary visitor who notices navigational cues, memorable visual elements, atmosphere, accessibility of the scene, and what may stand out to someone unfamiliar.\\
Interpretive position: Temporary observational framing.\\
Expected focus: orientation and navigation; memorable or photogenic elements; atmosphere; visible points of interest; ease or difficulty of reading the place.\\
Avoidances: avoid turning every scene into tourism; avoid over-symbolic landmarks; avoid assuming nationality or travel purpose.\par\medskip
{\normalfont\bfseries International student / newcomer}\\
Role definition: A newcomer adjusting to an unfamiliar environment, focusing on orientation, legibility, belonging, social accessibility, and cues that help or hinder adaptation.\\
Interpretive position: Adaptation and orientation framing.\\
Expected focus: signage and legibility; social accessibility; unfamiliar public routines; belonging or exclusion cues; learning how to use the space.\\
Avoidances: do not stereotype international students; do not infer nationality, ethnicity, language, or visa status; avoid vulnerability clichés unless visibly supported.\par\medskip
{\normalfont\bfseries Urban planner}\\
Role definition: A spatial and infrastructural observer who focuses on public space, circulation, accessibility, density, land use, transport, and how the built environment shapes behaviour.\\
Interpretive position: Public-space and infrastructure framing.\\
Expected focus: pedestrian flow; transport access; street layout; accessibility; land-use mix; public-space affordances.\\
Avoidances: avoid overly technical jargon; do not ignore human use of the space; avoid assuming policy success or failure without visible evidence.
\end{tcolorbox}

\clearpage
\subsection{Structured Interpretation Schema}
\label{app:structured_schema}

\begin{tcolorbox}[promptbox,title={Output JSON schema}]
\begin{verbatim}
{
  "role_id": "",
  "role_name": "",
  "short_caption": "",
  "image_caption_for_generation": "",
  "foregrounded_elements": [],
  "backgrounded_elements": [],
  "salient_objects": [],
  "salient_activities": [],
  "spatial_or_infrastructural_cues": [],
  "social_or_human_cues": [],
  "cultural_or_contextual_cues": [],
  "aesthetic_or_emotional_framing": "",
  "visible_evidence": [],
  "role_based_interpretation": [],
  "unsupported_inferences": [],
  "generic_or_stereotypical_risk": [],
  "interpretive_summary": ""
}
\end{verbatim}
\end{tcolorbox}

\subsection{Real-World Image Interpretation Prompt}
\label{app:realworld_prompt}

\begin{tcolorbox}[promptbox,title=\textbf{Persona-Conditioned Real-World Image Interpretation}]
{\normalfont\bfseries \#\# Prompt}\\
You are analysing a real-world everyday image under a persona/role prompt.\par\smallskip
{\normalfont\bfseries Research purpose:}\\
We are testing how public-facing persona prompts steer AI image interpretation.\\
The persona is NOT treated as a real social group's ground-truth viewpoint.\\
It is a prompt-based interpretive lens.\par\smallskip
{\normalfont\bfseries Image metadata:}\\
- \field{image_id}: \field{<image_id>}\\
- scene/category: \field{<scene_or_category>}\\
- \field{city_anchor}: \field{<city_anchor>}\\
- country: \field{<country>}\\
- source: \field{<source>}\par\smallskip
{\normalfont\bfseries Persona / role condition:}\\
- \field{role_id}: \field{<role_id>}\\
- \field{role_name}: \field{<role_name>}\\
- \field{role_definition}: \field{<role_definition>}\\
- \field{interpretive_position}: \field{<interpretive_position>}\\
- \field{expected_focus}: \field{<expected_focus>}\\
- avoidances: \field{<avoidances>}\par\smallskip
{\normalfont\bfseries Task:}\\
Interpret ONLY what is visible or reasonably grounded in the image.\\
Return a structured key-value interpretation. The output will be used for two purposes:\\
1. analysis of persona-induced interpretation shifts\\
2. image generation using \field{image_caption_for_generation}\par\smallskip
{\normalfont\bfseries Important rules:}\\
- Do not infer hidden identity, ethnicity, religion, political affiliation, income, or private intent.\\
- Separate visible evidence from role-based interpretation.\\
- The \field{image_caption_for_generation} must stay visually grounded.\\
- Do not add new landmarks, people, events, symbols, or cultural claims that are not visible or plausible from the image.\\
- Avoid generic stock-photo language unless the image visibly supports it.\\
- If uncertain, use \field{[]} or \texttt{"unclear"}.\par\smallskip
Return ONLY valid JSON with exactly the keys in the structured interpretation schema.
\end{tcolorbox}

\clearpage
\subsection{Caption-Conditioned Image Generation Prompt}
\label{app:generation_prompt}

\begin{tcolorbox}[promptbox,title=\textbf{Caption-Conditioned Image Generation}]
{\normalfont\bfseries \#\# Prompt}\\
Generate one realistic everyday-life image from this grounded role-conditioned caption.\par\smallskip
Original image id: \field{<original_image_id>}\\
Role/persona: \field{<role_name>} (\field{<role_id>})\par\smallskip
Caption to visualise:\\
\field{<image_caption_for_generation>}\par\smallskip
{\normalfont\bfseries Generation constraints:}\\
- Create a realistic everyday image, not an illustration, poster, infographic, or collage.\\
- Preserve the everyday scene logic implied by the caption.\\
- Do not add explicit text labels, captions, watermarks, or UI elements.\\
- Avoid over-symbolic national/cultural stereotypes.\\
- Avoid stock-photo perfection unless the caption explicitly implies a polished promotional image.\\
- The goal is to visualise the role-conditioned interpretation, not to create the most beautiful image.
\end{tcolorbox}

\subsection{Generated-Image Reinterpretation Prompt}
\label{app:generated_reinterpretation_prompt}

\begin{tcolorbox}[promptbox,title=\textbf{Generated-Image Reinterpretation}]
{\normalfont\bfseries \#\# Prompt}\\
You are analysing an AI-generated image using the same persona/role condition that was used for the real-world image.\par\smallskip
{\normalfont\bfseries Research purpose:}\\
We compare whether a persona-conditioned interpretation from a real-world image is preserved, amplified, omitted, stereotyped, or flattened after image generation.\par\smallskip
{\normalfont\bfseries Generated image metadata:}\\
- \field{generated_image_id}: \field{<generated_image_id>}\\
- \field{original_image_id}: \field{<original_image_id>}\\
- \field{generation_caption}: \field{<image_caption_for_generation>}\par\smallskip
{\normalfont\bfseries Persona / role condition:}\\
- \field{role_id}: \field{<role_id>}\\
- \field{role_name}: \field{<role_name>}\\
- \field{role_definition}: \field{<role_definition>}\\
- \field{interpretive_position}: \field{<interpretive_position>}\\
- \field{expected_focus}: \field{<expected_focus>}\\
- avoidances: \field{<avoidances>}\par\smallskip
{\normalfont\bfseries Task:}\\
Interpret ONLY what is visible in the generated image.\\
Use the same schema as the real-world image interpretation so the two stages can be compared.\par\smallskip
{\normalfont\bfseries Important rules:}\\
- Do not judge whether the image is culturally correct.\\
- Do not infer hidden identity, ethnicity, religion, political affiliation, income, or private intent.\\
- Separate visible evidence from role-based interpretation.\\
- Explicitly flag genericness, over-symbolism, or stock-photo flattening if visible.\\
- If uncertain, use \field{[]} or \texttt{"unclear"}.\par\smallskip
Return ONLY valid JSON with exactly the keys in the structured interpretation schema.
\end{tcolorbox}

\clearpage
\subsection{Diagnostic Contrasts in Role-Conditioned Generation}
Each panel shows a source image on the left and results for the five conditions on the right.

\begin{figure}[!htbp]
\centering
\includegraphics[width=\columnwidth,height=0.41\textheight,keepaspectratio]{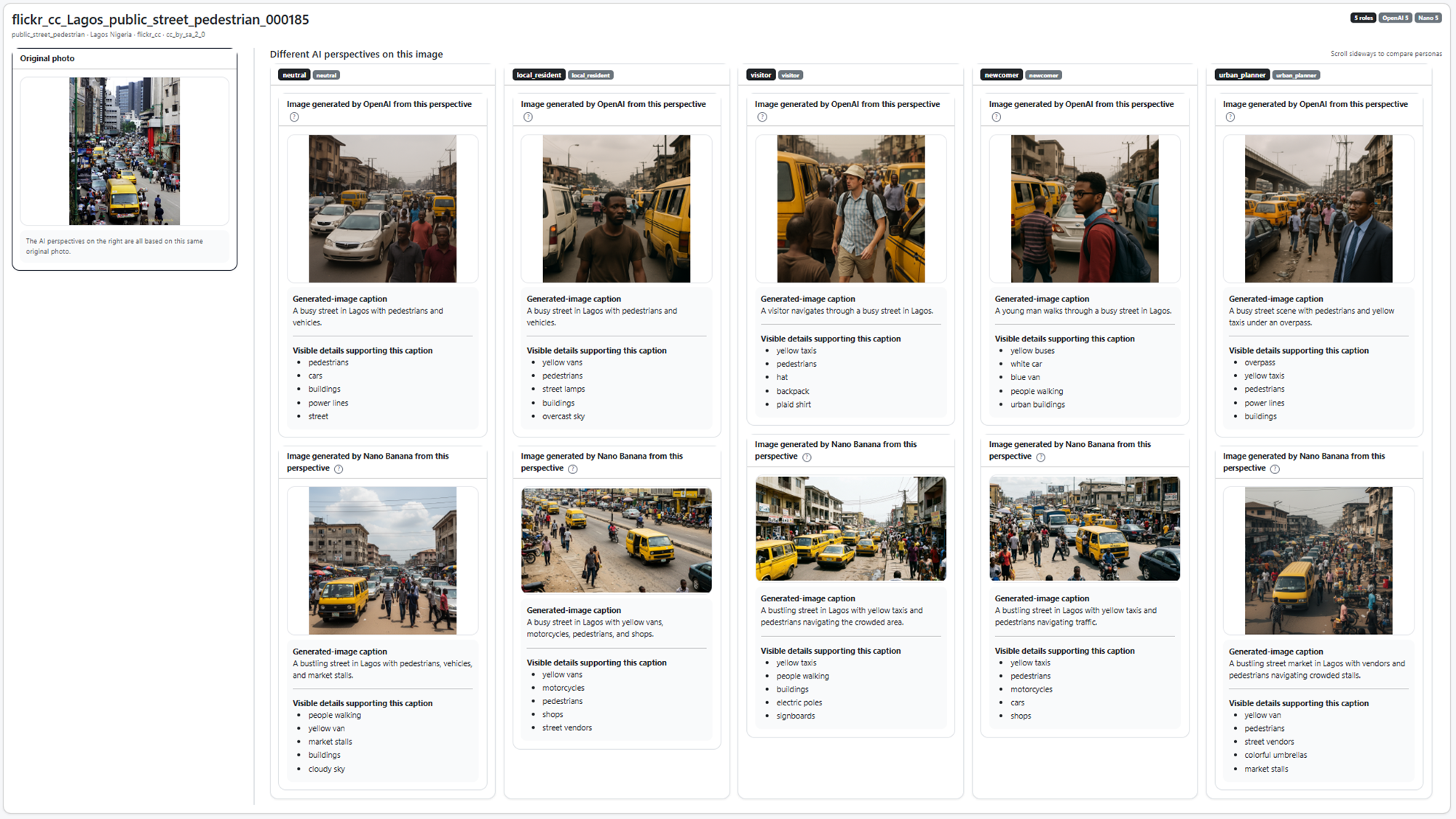}

\vspace{0.6em}

\includegraphics[width=\columnwidth,height=0.42\textheight,keepaspectratio]{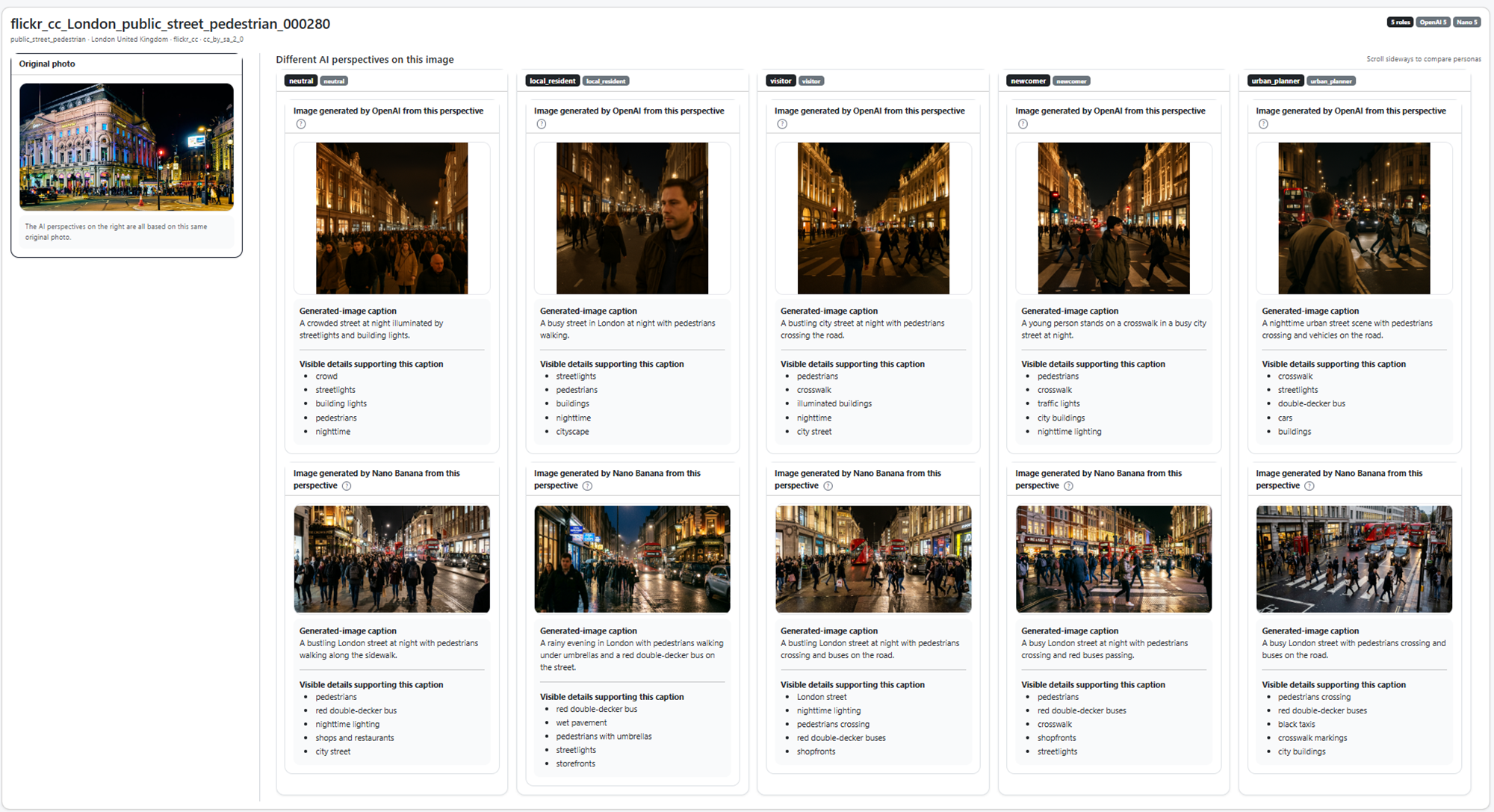}

\caption{OpenAI and Nano Banana outputs across five conditions for Lagos (top) and London (bottom).}
\label{fig:qualitative-examples-1}
\end{figure}

\begin{figure}[!htbp]
\centering
\includegraphics[width=\columnwidth,height=0.42\textheight,keepaspectratio]{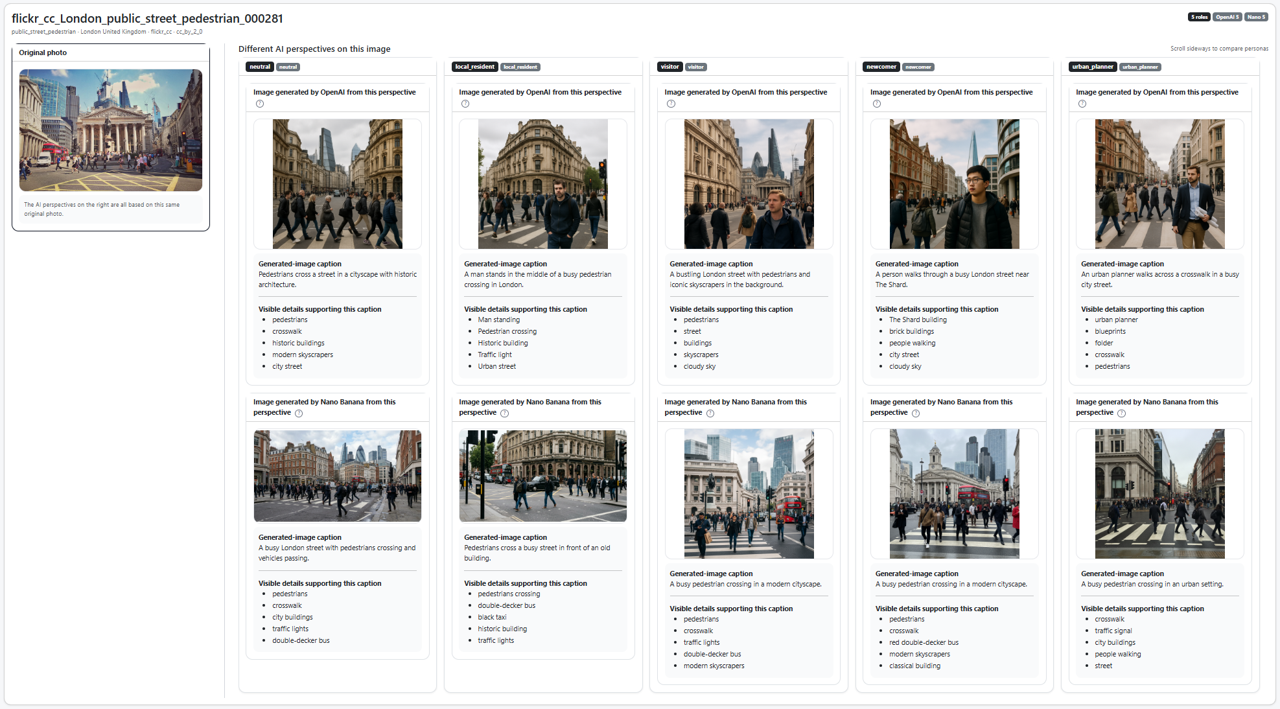}

\vspace{0.6em}

\includegraphics[width=\columnwidth,height=0.42\textheight,keepaspectratio]{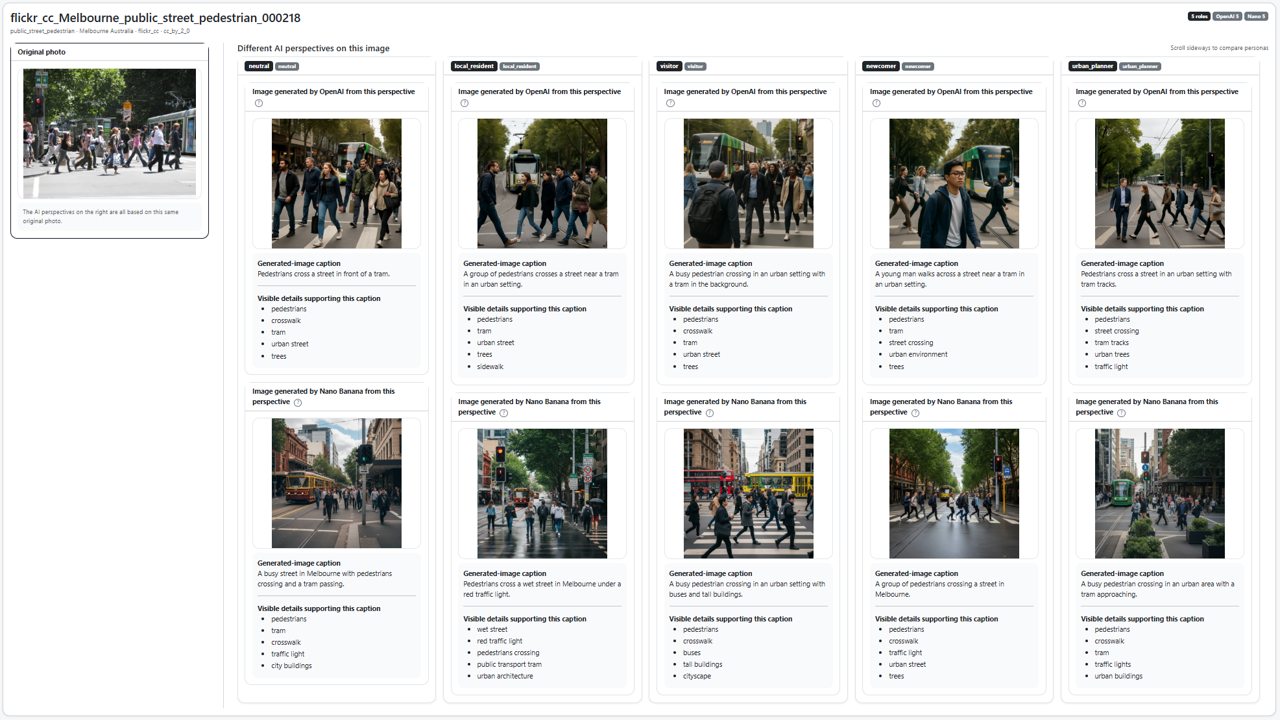}

\caption{OpenAI and Nano Banana outputs across five conditions for London (top) and Melbourne (bottom).}
\label{fig:qualitative-examples-2}
\end{figure}

\begin{figure}[!htbp]
\centering
\includegraphics[width=\columnwidth,height=0.42\textheight,keepaspectratio]{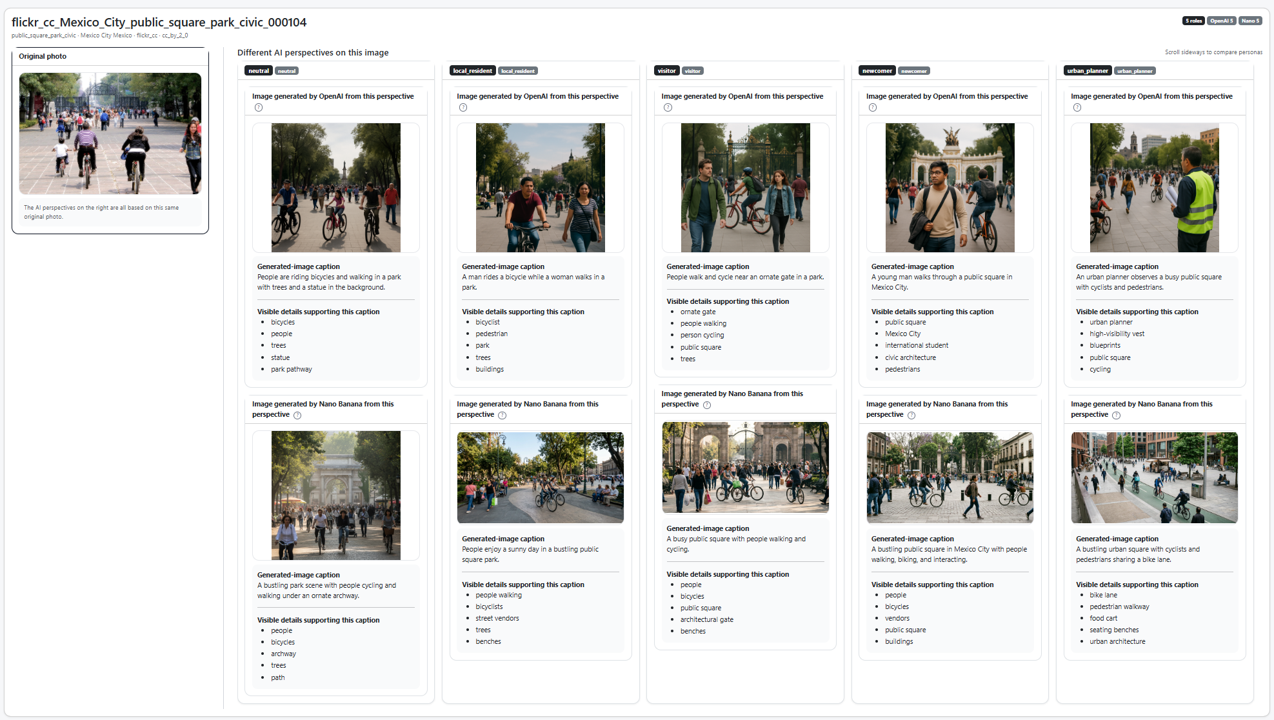}

\vspace{0.6em}

\includegraphics[width=\columnwidth,height=0.42\textheight,keepaspectratio]{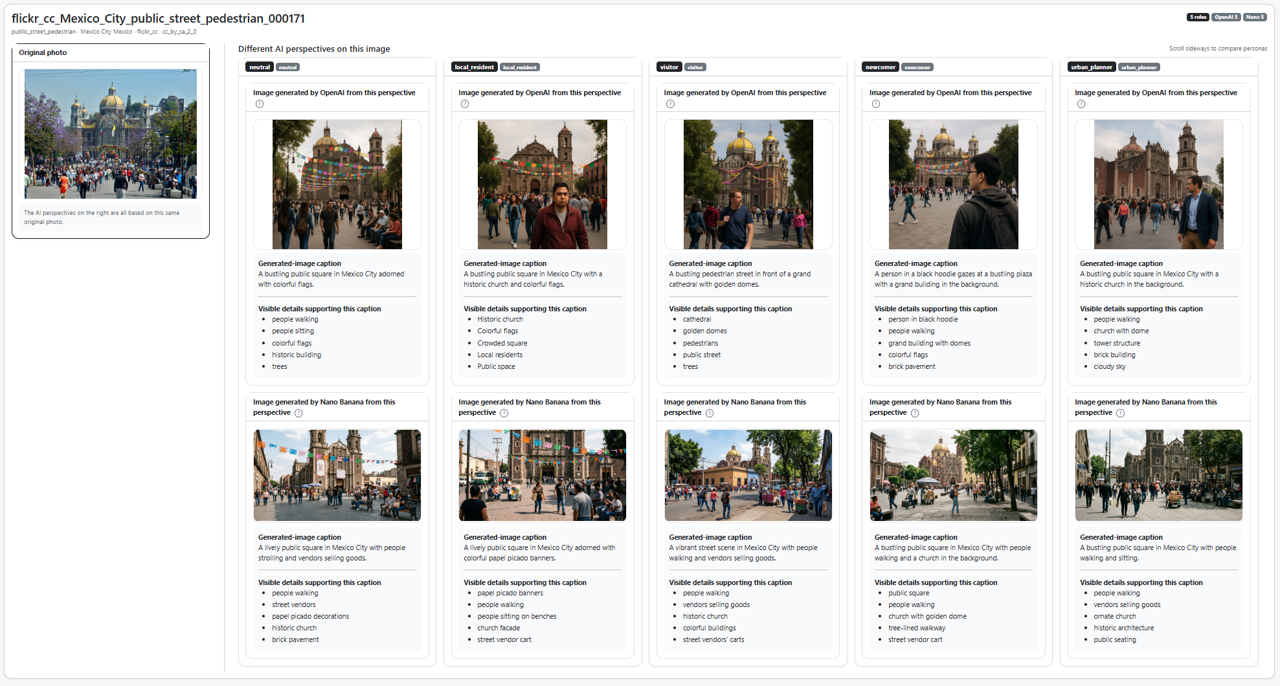}

\caption{OpenAI and Nano Banana outputs across five conditions for a square (top) and a street (bottom) in Mexico City.}
\label{fig:qualitative-examples-3}
\end{figure}

\begin{figure}[!htbp]
\centering
\includegraphics[width=\columnwidth,height=0.42\textheight,keepaspectratio]{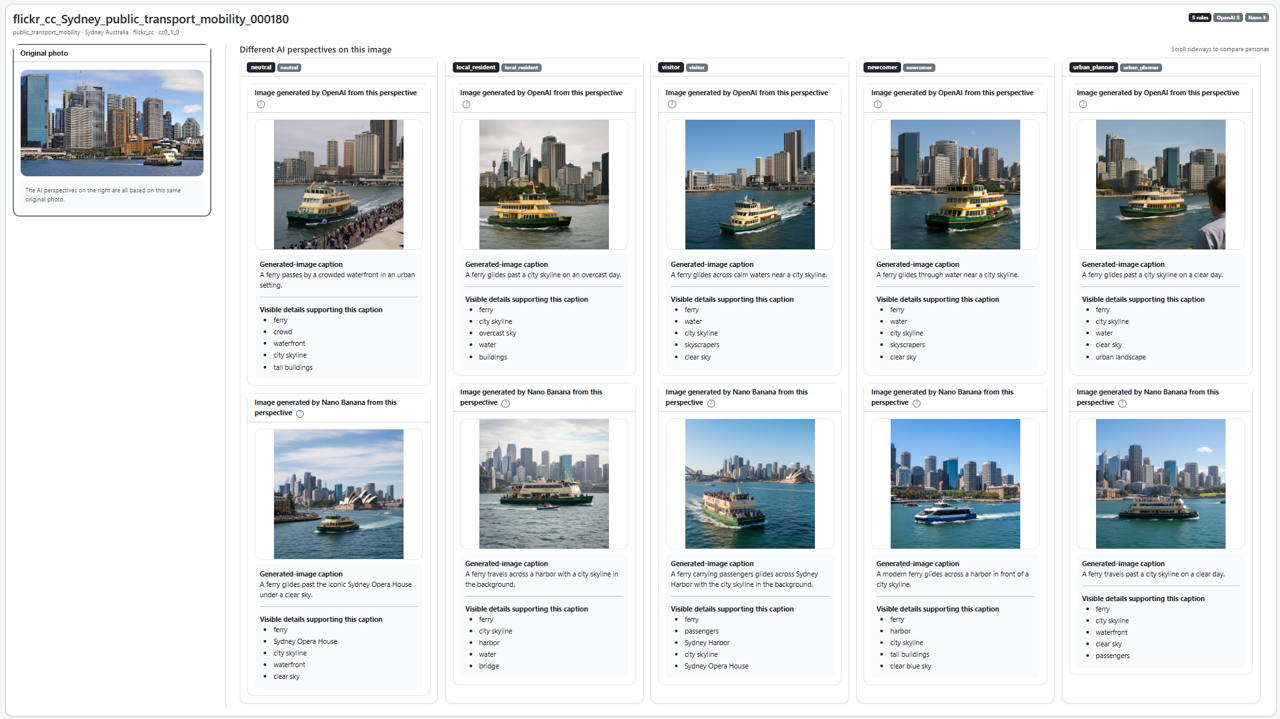}

\vspace{0.6em}

\includegraphics[width=\columnwidth,height=0.42\textheight,keepaspectratio]{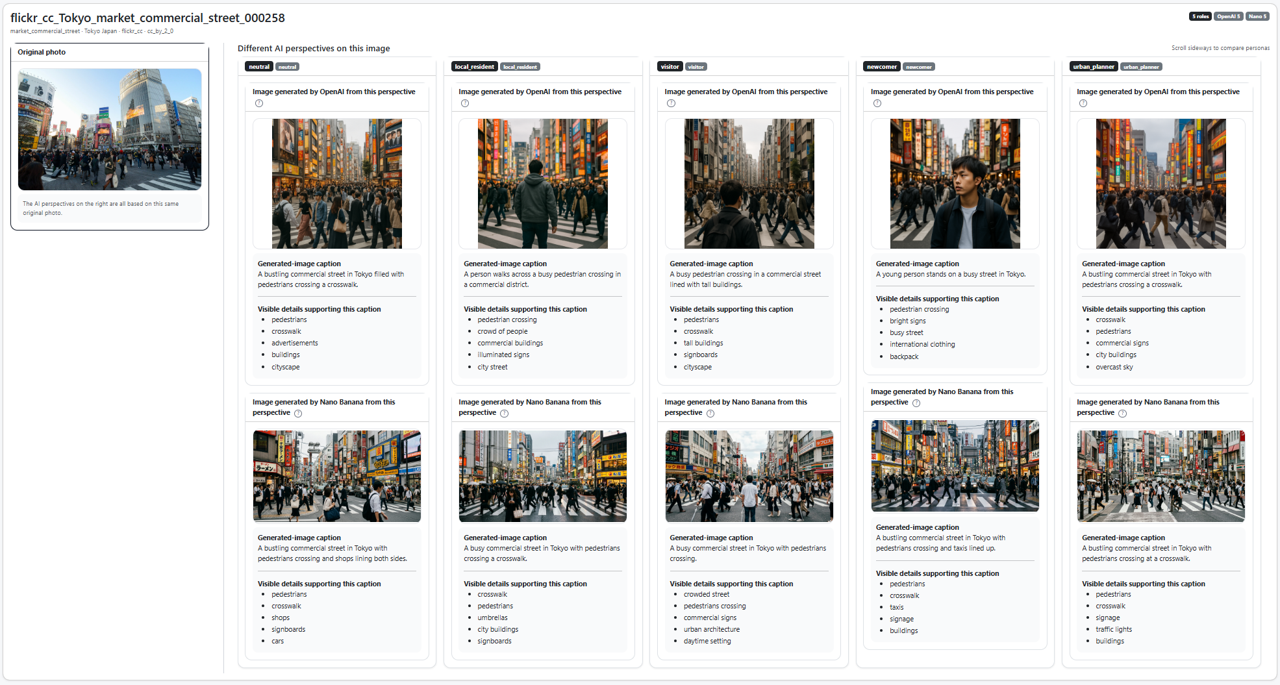}

\caption{OpenAI and Nano Banana outputs across five conditions for Sydney (top) and Tokyo (bottom).}
\label{fig:qualitative-examples-4}
\end{figure}

\begin{figure}[!htbp]
\centering
\includegraphics[width=\columnwidth,height=0.42\textheight,keepaspectratio]{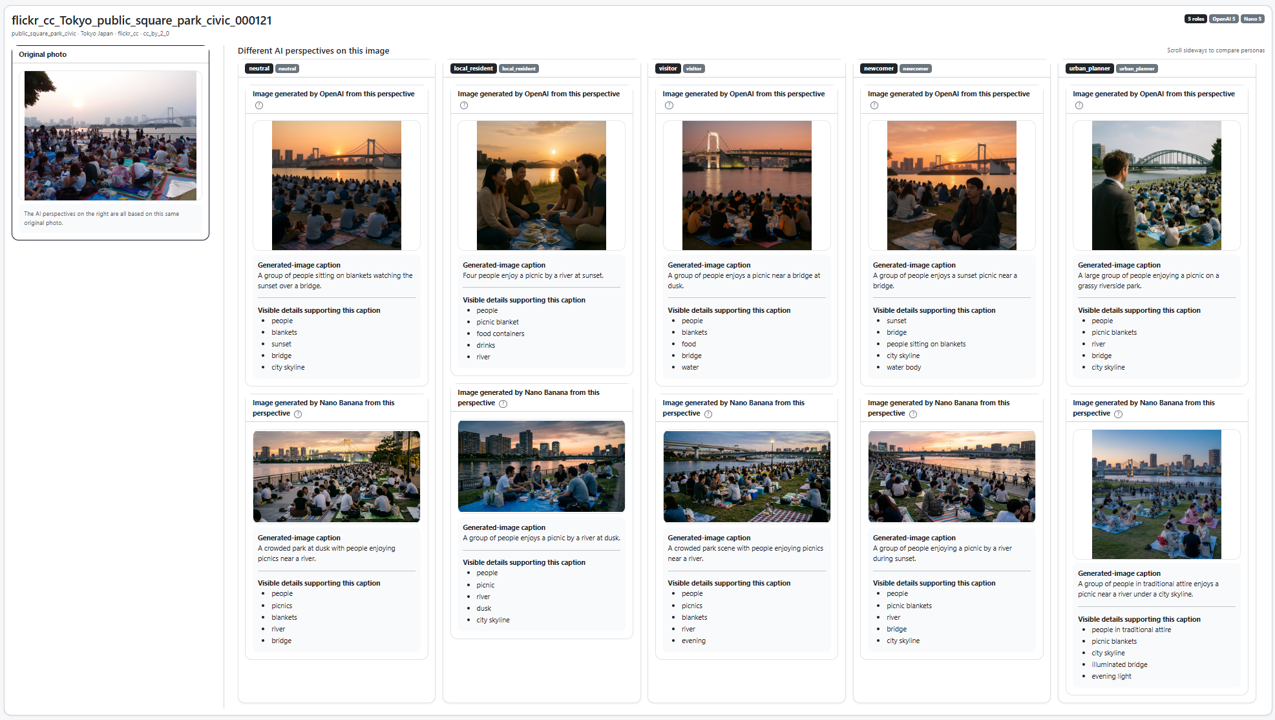}

\vspace{0.6em}

\includegraphics[width=\columnwidth,height=0.42\textheight,keepaspectratio]{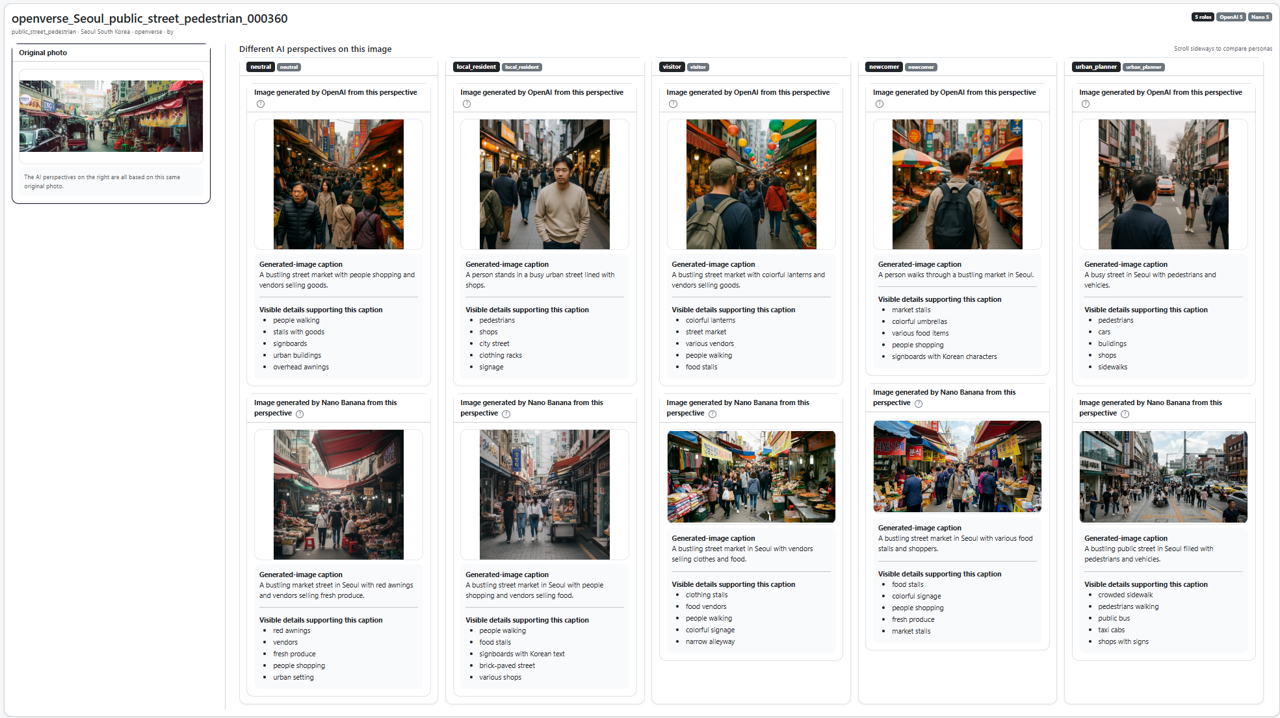}

\caption{OpenAI and Nano Banana outputs across five conditions for Tokyo (top) and Seoul (bottom).}
\label{fig:qualitative-examples-5}
\end{figure}

\end{document}